\documentclass[11pt]{article}

\usepackage[final]{acl}

\usepackage{times}
\usepackage{latexsym}
\usepackage{soul}
\usepackage[T1]{fontenc}
\usepackage[utf8]{inputenc}
\usepackage{microtype}
\usepackage{inconsolata}

\usepackage{pifont}

\definecolor{multiagent}{HTML}{1F8A8F}

\usepackage{graphicx,booktabs,xcolor}
\usepackage[most]{tcolorbox}
\definecolor{traceright}{HTML}{1B6B43}
\definecolor{tracewrong}{HTML}{9B2C1F}
\definecolor{traceimage}{HTML}{B45F06}

\usepackage{colortbl}

\newcommand{\cmark}{\textcolor{teal!80!black}{\ding{51}}}
\newcommand{\xmark}{\textcolor{black!25}{\ding{55}}}
\newcommand{\pmark}{\textcolor{orange!85!black}{$\boldsymbol{\sim}$}}

\usepackage[most]{tcolorbox}
\usepackage{graphicx}
\usepackage{booktabs}
\usepackage{natbib}
\usepackage{hyperref}
\usepackage{float}
\usepackage{amsmath}
\usepackage{amssymb}
\usepackage{enumitem}
\usepackage{xcolor}
\usepackage{caption}

\usepackage{fontawesome5}

\definecolor{multiagent}{HTML}{1F8A8F}
\newcommand{\specialisticon}[1]{\tikz[baseline=-0.55ex, x=1.15ex, y=1.15ex]{#1}\hspace{0.6em}}
\newcommand{\allagree}{\specialisticon{%
  \foreach \x in {0, 1.25, 2.5} \fill[multiagent] (\x,0) circle (0.5);}}
\newcommand{\twoagree}{\specialisticon{%
  \foreach \x in {0, 1.25} \fill[multiagent] (\x,0) circle (0.5);
  \fill[black!50] (2.05,-0.45) rectangle (2.95,0.45);}}
\newcommand{\noneagree}{\specialisticon{%
  \fill[black!50] (0,0) circle (0.5);
  \fill[black!50] (0.8,-0.45) rectangle (1.7,0.45);
  \fill[black!50] (1.95,-0.45) -- (3.05,-0.45) -- (2.5,0.55) -- cycle;}}

\title{Ask Less, Ask Right: Evaluating Multi-Turn History Taking in Single- and Multi-Specialty Clinical LLM Agents}

\author{
  Aniruddha Mukherjee\thanks{All authors contributed equally to this work.}
  \quad Adithya Ubaradka\footnotemark[1]
  \quad Hrishikesh Haritas\footnotemark[1] \\
  Carnegie Mellon University \\
  \texttt{\{anirudd2, aubaradk, hharitas\}@andrew.cmu.edu} \\[2pt]
}

\newif\ifshowcomments
\showcommentstrue
\soulregister\cite7
\soulregister\citep7
\soulregister\citet7
\soulregister\ref7

\ifshowcomments
  \sethlcolor{yellow!35}
  \newcommand{\authnote}[3]{{\color{#1}\footnotesize\textbf{[#2:} #3\textbf{]}}}
  \newcommand{\ani}[1]{\authnote{blue!75!black}{Ani}{#1}}
  \newcommand{\adi}[1]{\authnote{teal!80!black}{Adi}{#1}}
  \newcommand{\hri}[1]{\authnote{violet!85!black}{Hri}{#1}}
  \newcommand{\todo}[1]{\authnote{red!80!black}{TODO}{#1}}

  \newcommand{\cut}[1]{{\color{gray}\st{#1}}}
  
\else
  \newcommand{\ani}[1]{}
  \newcommand{\adi}[1]{}
  \newcommand{\hri}[1]{}
  \newcommand{\todo}[1]{}

  \newcommand{\cut}[1]{}
  
\fi

\usepackage{tabularx}
\usepackage{tikz}
\usetikzlibrary{positioning,arrows.meta,shapes.misc,shapes.geometric,fit,backgrounds,calc,decorations.pathreplacing}
\definecolor{frozen}{RGB}{40,90,170}
\definecolor{trained}{RGB}{200,50,30}
\definecolor{docq}{RGB}{214,226,250}
\definecolor{patans}{RGB}{253,224,190}
\definecolor{handoff}{RGB}{120,40,140}
\definecolor{chartc}{RGB}{226,242,226}
\definecolor{padc}{RGB}{255,248,200}
\newcommand{\flame}{\tikz[baseline=-0.6ex]{\fill[orange!90!red] (0,-0.11) .. controls (-0.13,-0.11) and (-0.13,0.05) .. (0,0.2) .. controls (0.13,0.05) and (0.13,-0.11) .. (0,-0.11); \fill[yellow!90!orange] (0,-0.09) .. controls (-0.06,-0.09) and (-0.06,0.0) .. (0,0.07) .. controls (0.06,0.0) and (0.06,-0.09) .. (0,-0.09);}}
\newcommand{\snow}{\tikz[baseline=-0.6ex]{\foreach \a in {0,60,120}{\draw[frozen,thick] (\a:0.11)--(\a+180:0.11);}}}

\tikzset{
  >={Stealth[length=2.2mm]},
  box/.style={rectangle,rounded corners=3pt,draw,align=center,font=\small,inner sep=4pt},
  agentT/.style={box,draw=trained,fill=red!4,very thick},
  agentF/.style={box,draw=frozen,fill=blue!4,thick},
  patient/.style={box,draw=orange!70!black,fill=orange!10,thick},
  casebox/.style={box,draw=gray!70,fill=gray!8},
  note/.style={font=\scriptsize\itshape,text=black!70,align=center},
  flow/.style={->,thick,black!75},
  hflow/.style={->,very thick,handoff},
  pflow/.style={<->,thick,orange!70!black,dashed},
  qbub/.style={rectangle,rounded corners=2pt,fill=docq,draw=frozen!60,minimum width=13mm,minimum height=2.6mm,inner sep=1pt,font=\tiny},
  abub/.style={rectangle,rounded corners=2pt,fill=patans,draw=orange!70!black,minimum width=13mm,minimum height=2.6mm,inner sep=1pt,font=\tiny},
  pad/.style={rectangle,draw=yellow!50!black,dashed,fill=padc,align=left,font=\tiny,inner sep=2pt},
  chart/.style={rectangle,rounded corners=3pt,draw=green!45!black,fill=chartc,thick,align=center,font=\small},
  stage/.style={box,minimum height=17mm,text width=29mm,fill=white},
  stagehead/.style={font=\small\bfseries},
}

\begin{document}
\maketitle

\begin{abstract}
  LLM doctors are increasingly popular due to their accessibility, speed and low cost. However, most benchmarks evaluating them are exam-style MCQs - where the full case history is available ab initio and 4 options are provided. Whereas, in the real clinics, patients arrive with an initial complaint, and clinicians ask questions to uncover key case information to make a diagnosis i.e. a multi-turn conversation. Several works examine the drop in performance from exam-style benchmarks to realistic multi-turn settings without 4 answer choices (i.e. free text evaluation). Recently, Multi-agent clinical LLM frameworks, which mimic a hospital -- with various agents specializing in different fields of medicine -- have emerged as the new standard for LLM medical diagnosis. However, Multi-agent frameworks have only been evaluated on exam-style benchmarks. Remedying this, we measure the deterioration of single and multi-agents when switching from these benchmarks to the realistic multi-turn free text setup across $1{,}389$ cases ($1{,}269$ MedQA and $120$ NEJM). Importantly, both frameworks are given the same limit on the number of questions they can ask. On MedQA, single-agent frameworks drop from $85.0\%$ to $39.8\%$, multi-agents drop from $84.6\%$ to $46.4\%$. This reduction in deterioration is backed by the higher fraction of patient facts uncovered through conversations. While the gap has reduced in multi-agent frameworks, it is still significant. To this end, we propose techniques including better architectures (the hub) and applying post-training techniques through GRPO-RLVR (left for future work) to improve the doctor's question asking abilities.
\end{abstract}

\begin{figure}[h]
    \centering
    \includegraphics[width=\columnwidth]{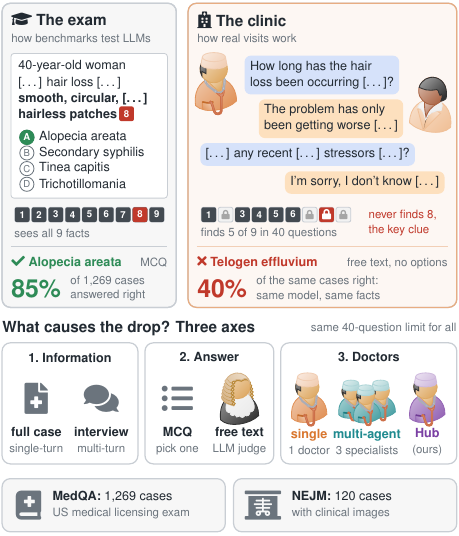}
    \caption{\textbf{From the exam to the clinic.} The same LLM doctor drops from 85\% to 40\% on MedQA when it must interview a patient and answer without options. In this example, it never uncovers the key finding (fact 8). We study this drop along three axes: information, answer format and doctors.}
    \label{fig:teaser}
\end{figure}

\section{Introduction}
\label{sec:intro}
The use of Large Language Models (LLMs) to provide diagnoses is increasingly popular, with $200$ million ChatGPT users (1 in 4) asking health-related questions each week and $5\%$ of all messages being health-related \citep{openai2026healthcare, kff2026ai}. The use of LLMs for healthcare is an active field of NLP research \citep{singhal2023large,thirunavukarasu2023large,tu2025towards}.
However, most benchmarks which evaluate doctor LLMs are not realistic, and instead resemble exams (Figure~\ref{fig:teaser} top-left). They give an LLM the entire patient's history, exam findings, test results and other relevant information and then ask it to choose the most likely diagnosis from four options. These benchmarks \citep{jin2021disease, pal2022medmcqa} omit a key challenge in medical diagnosis: interacting with the patient to uncover such information and using this information to make a diagnosis without candidate options. The union of all information required for the diagnosis is termed the \emph{Case Vignette}, and providing the whole Case Vignette \textit{at once} is termed the \emph{Single-Turn} evaluation setting. In addition, we refer to the setting where $4$ options are provided as \emph{MCQ}. An example of a Single-Turn MCQ is illustrated in Figure \ref{fig:teaser}.

% \begin{figure}[t]
%     \centering
%     \small
%     \fbox{\begin{minipage}{0.95\linewidth}
%     \textbf{Case vignette.} A 3855-g newborn is examined shortly after birth. She was delivered at 40 weeks' gestation by cesarean delivery because of breech presentation. Pregnancy was otherwise uncomplicated. Physical examination shows asymmetric thigh creases. The left leg is shorter than the right leg and positioned in external rotation.\\[3pt]
%     \textbf{Question.} Which of the following is the most likely underlying cause of this patient's findings?\\[2pt]
%     (A) Fracture of the femoral neck\\
%     (B) Inflammation of the hip synovium\\
%     (C) Abnormal development of the acetabulum \hfill \textbf{(correct)}\\
%     (D) Displacement of the femoral epiphysis
%     \end{minipage}}
%     \caption{An exam-style \emph{Single-Turn MCQ (MedQA~\citep{jin2021disease}, case 29). The whole case vignette and four options are given at once.}}
%     \label{fig:exam}
% \end{figure}

% Facts are verbatim from data/mediq_medqa_dev.jsonl (id 250).
% Dialogue is verbatim from the single agent's free-text interview of that case.
\begin{figure}[h]
    \centering
    \footnotesize
    \fbox{\begin{minipage}{0.95\linewidth}
    \textbf{Atomic facts held by the patient LLM.}\\[2pt]
    \textbf{1. A 40-year-old woman has hair loss.} \hfill \emph{(initial complaint)}\\
    2. She was in her usual health until this month.\\
    3. She noticed more and more hair on her pillow.\\
    4. The problem has only been getting worse.\\
    5. Clumps of hair come out when she shampoos.\\
    6. She has no other symptoms.\\
    7. Her past medical history is unremarkable.\\
    8. Her scalp has smooth, circular, hairless patches.\\
    9. A firm tug removes almost all of the hair.\\[3pt]
    \textbf{Doctor:} How long has the hair loss been occurring [\dots]?\\
    \textbf{Patient:} [\dots] only been getting worse [\dots] \hfill \emph{(facts 3--5)}\\
    \textbf{Doctor:} [\dots] any recent [\dots] life stressors [\dots]?\\
    \textbf{Patient:} I'm sorry, I don't know the answer to that.
    \end{minipage}}
    \caption{The case in Figure~\ref{fig:teaser} converted into atomic facts (shortened here) for a patient simulator~\citep{li2024mediq, johri2025evaluation}. The doctor sees only the first fact and must ask for the rest. In this excerpt from one of our \emph{Multi-Turn Free Text} interviews, the doctor never uncovers fact 8, the key clue.}
    \label{fig:freetext}
\end{figure}

In contrast, there are several benchmarks which test medical LLMs in realistic settings. For instance, CRAFT-MD \citep{johri2025evaluation} uses these exam-style benchmarks to feed patient simulators, i.e.\ a Case Vignette is converted into a set of atomic facts (Figure~\ref{fig:freetext}) which are given to a patient LLM. These patient LLMs arrive at the doctor with an initial complaint, and only provide information when asked by the doctor. If the doctor asks for information outside the scope of the atomic facts, the patient LLM responds with ``I don't know''. The doctor uncovers case information through iterative interactions with the patient and finally makes a diagnosis. This evaluation setting is termed \emph{Multi-Turn} conversation, and making a diagnosis without candidate options is termed \emph{Free Text} evaluation. And example of a Multi-Turn Free Text interview is illustrated in Figure \ref{fig:teaser} and \ref{fig:freetext}.

% \begin{figure}[t]
%     \centering
%     \small
%     \fbox{\begin{minipage}{0.95\linewidth}
%     \textbf{Atomic facts held by the patient LLM.}\\[2pt]
%     \textbf{1. A 3855-g newborn was examined shortly after birth.} \hfill \emph{(initial complaint)}\\
%     2. The newborn was delivered at 40 weeks' gestation.\\
%     3. The newborn was delivered by cesarean delivery.\\
%     4. The cesarean delivery was due to breech presentation.\\
%     5. The pregnancy was otherwise uncomplicated.\\
%     6. Physical examination showed asymmetric thigh creases.\\
%     7. The left leg was shorter than the right leg.\\
%     8. The left leg was positioned in external rotation.\\[4pt]
%     \textbf{Doctor:} Which part of the body or which organ system is affected in the newborn?\\
%     \textbf{Patient:} Asymmetric thigh creases. The left leg was shorter than the right leg [\dots] in external rotation. \hfill \emph{(facts 6--8)}\\
%     \textbf{Doctor:} Has the newborn had any difficulty moving the left leg [\dots]?\\
%     \textbf{Patient:} I'm sorry, I don't know the answer to that.
%     \end{minipage}}
%     \caption{The case in Figure~\ref{fig:exam} converted into atomic facts for a patient simulator~\citep{li2024mediq, johri2025evaluation}. The doctor sees only the first fact and must ask for the rest. The exchange is an excerpt from one of our \emph{Multi-Turn Free Text} interviews.}
%     \label{fig:freetext}
% \end{figure}

Several works \citep{li2024mediq, johri2025evaluation, schmidgall2026agentclinic, laban2026llms} examine the performance deterioration when switching from \emph{Single-Turn MCQ} settings to realistic \emph{Multi-Turn Free Text} settings. {Importantly, this deterioration was strongly observed even when both settings were based on the \textit{same medical information}}. This helps attribute the gap to the LLM's ability to converse with the patient and effectively uncover key information before making a diagnosis. 

{Prior work also attempts to bridge this gap. For instance, DoctorAgent-RL \citep{feng2025doctoragent} employs Reinforcement Learning to train a doctor LLM through multi-turn consultations with a patient agent. CaRT \citep{CaRT-Paper} teaches doctor LLMs when they have asked enough to stop.}

In parallel to these efforts, there is growing interest in the use of multiple agents that work cooperatively to provide a diagnosis. The most popular approach is to mimic the setup of a hospital, where a general practitioner serves as the patient's first point of contact. These general practitioners study the patient's case and route them to the various specialists for further diagnosis. For instance, in MMedAgent-RL \citep{xia2026mmedagent}, a triage general practitioner routes the case to specialists and an attending general practitioner combines their opinions into the diagnosis, with both general practitioners trained using GRPO. {Other works include MedAgents \citep{tang-etal-2024-medagents} and MDAgents \citep{MDAgents}, which coordinate teams of specialist agents through discussion.
However, most \emph{Multi-Agent} frameworks have mostly been evaluated on \emph{Single-Turn MCQ} benchmarks and not in \emph{Multi-Turn Free Text} settings. Moreover, existing solutions which aim to improve this interaction ability do not easily adapt to multi-agent frameworks.}

Therefore, we make the following contributions:
\begin{itemize}[nosep, leftmargin=*]
    \item We evaluate single-agent and multi-agent doctors in \emph{Single-Turn} and \emph{Multi-Turn} settings, with both \emph{MCQ} and \emph{Free Text} answers, on $1{,}269$ MedQA cases and $120$ NEJM cases, with and without their clinical image. Every system is given the same 40-question budget. To the best of our knowledge, such an evaluation has not been done rigorously under controlled parameters.
    \item We propose the Hub, a new multi-agent architecture, which aims to ask fewer and better questions. Our evaluations show that the frozen Hub is more efficient (in terms of number of questions asked, and question productivity) than multi-agent on the MCQ setting.
\end{itemize}

We find that both frameworks deteriorate sharply from \emph{Single-Turn MCQ} to \emph{Multi-Turn Free Text}, with single agents dropping from $85.0\%$ to $39.8\%$ and multi-agents from $84.6\%$ to $46.4\%$ on MedQA. Notably, Multi-agents deteriorate lesser, reflected by them uncovering a higher fraction of information ($46.6\%$ vs.\ $28.6\%$ of the patient's facts in MCQ interviews). {However, across both frameworks we observe repetition of questions, and rarely ask for labs/vitals/scans and tend to burn through the question budget.}

\begin{table}[t]
    \centering
    \fontsize{8}{9.5}\selectfont
    \newcommand{\colhead}[1]{\rotatebox[origin=l]{90}{\scriptsize\textbf{#1}}}
    \renewcommand{\arraystretch}{1.1}
    \setlength{\tabcolsep}{3.6pt}
    \begin{tabular}{lcccccc}
        \toprule
        \textbf{Work} & \colhead{Multi-turn} & \colhead{Multi-agent} & \colhead{Free text} & \colhead{Matched budget} & \colhead{RL} & \colhead{Failure analysis} \\
        \midrule
        MediQ~\citep{li2024mediq}                 & \cmark & \xmark & \xmark & \xmark & \xmark & \pmark \\
        CRAFT-MD~\citep{johri2025evaluation}      & \cmark & \xmark & \cmark & \xmark & \xmark & \cmark \\
        AgentClinic~\citep{schmidgall2026agentclinic} & \cmark & \xmark & \cmark & \xmark & \xmark & \pmark \\
        DoctorAgent-RL~\citep{feng2025doctoragent} & \cmark & \xmark & \cmark & \xmark & \cmark & \xmark \\
        \addlinespace[3pt]
        MedAgents~\citep{tang-etal-2024-medagents} & \xmark & \cmark & \xmark & \xmark & \xmark & \pmark \\
        MDAgents~\citep{MDAgents}                 & \xmark & \cmark & \xmark & \xmark & \xmark & \pmark \\
        MMedAgent-RL~\citep{xia2026mmedagent}     & \xmark & \cmark & \xmark & \xmark & \cmark & \xmark \\
        \addlinespace[3pt]
        MAI-DxO~\citep{nori2025sequential}        & \cmark & \cmark & \cmark & \xmark & \xmark & \pmark \\
        MEDDxAgent~\citep{rose2025meddxagent}     & \cmark & \cmark & \cmark & \xmark & \xmark & \pmark \\
        \midrule
        \rowcolor{teal!8}
        \textbf{Ours}                             & \cmark & \cmark & \cmark & \cmark & \pmark & \cmark \\
        \bottomrule
    \end{tabular}
    \caption{\textbf{Comparison with related clinical LLM frameworks.} Prior work studies single-agent interviews, single-turn teams, or multi-turn teams without a matched budget. Ours compares single- and multi-agent doctors under a matched 40-question budget across MCQ and free-text diagnosis, with failure analysis and ongoing RL (\cmark~yes, \pmark~partial/in progress, \xmark~no).}
    \label{tab:related}
\end{table}

\section{Related Work}
\label{sec:related}
Several approaches try to close this gap between \emph{Single-Turn MCQ} and \emph{Multi-Turn Free Text} performance for Single Agents~\citep{li2024mediq, hu2024uot}. Several post-training methods exist including: ALFA~\citep{li2025alfa} which aligns question asking with preference data, CaRT~\citep{CaRT-Paper} fine-tunes on counterfactual pairs of conversations to teach when to stop asking, and DoctorAgent-RL~\citep{feng2025doctoragent}, DoctorR1~\citep{lai2025doctorr1} and ProMed~\citep{ding2026promed} use reinforcement learning. However, these technqiues are not easily adaptable to multi-agent frameworks. Where the problem of interactions is interleaved with multi-agent cooperation, and techniques such as DPO do not scale well across multiple depedent agents. Meanwhile, multi-agent frameworks mimic a hospital and have mostly been studied in the \emph{Single-Turn MCQ} setting. MedAgents~\citep{tang-etal-2024-medagents} recruits domain experts for a zero-shot collaborative discussion, and MDAgents~\citep{MDAgents} assigns each case to a single doctor or a team depending on its complexity. MMedAgent-RL~\citep{xia2026mmedagent} routes the case from a triage doctor to specialists, whose opinions an attending doctor combines into the diagnosis, and trains both the triage and attending doctors with GRPO~\citep{shao2024deepseekmathpushinglimitsmathematical}. Multi-agent GRPO has since been extended to cooperative settings~\citep{liu2026llm}. All of these give every agent the full case vignette. Some recent multi-agent frameworks perform \emph{Multi-Turn Free Text Evaluation}. MAI-DxO~\citep{nori2025sequential} orchestrates a panel of virtual doctors that request history and tests step by step on NEJM cases, and MEDDxAgent~\citep{rose2025meddxagent} combines iterative history taking with modular tools for differential diagnosis. However, neither compares the multi-agent framework with a single agent that may ask the same number of questions, so it is unclear whether gains come from the architecture or from asking more i.e. the evaluation is confounded. Neither ablates the effect of MCQs vs Free Text compared to Single-Turn vs Multi-Turn. Finally, the analysis of this deterioration is scarce. Table~\ref{tab:related} summarizes these differences.

\section{Data}
\label{sec:data}

Our {main dataset is MedQA}~\citep{jin2021disease} from MediQ~\citep{li2024mediq}, which contains $1{,}272$ exam-style questions covering diagnosis, treatment, and pharmacology in its validation set. This data was sourced from the US medical examination taken by millions of doctors (USMLE) and is therefore grounded in expert opinion. MediQ splits each Case Vignette into atomic facts (11.2 per case on average) which form the basis for patient simulation. Generalizing beyond exams, we also use the $120$ New England Journal of Medicine (NEJM) cases as presented by AgentClinic~\citep{schmidgall2026agentclinic}, which come from the NEJM Image Challenge. Each question has $5$ options and tougher than USMLE (as experienced by humans). 
These datasets have several strengths which make them apt for our task. Firstly, the \emph{Single-Turn} and \emph{Multi-Turn} settings are built from the \textit{same medical information}, so any drop in accuracy can be attributed to the conversation rather than being confounded by medical knowledge. Second, MedQA is the standard benchmark for multi-agent frameworks~\citep{tang-etal-2024-medagents, MDAgents}, making our numbers comparable to prior work.

Our datasets did not need pre-processing - aside from pruning a negligible number of cases for formatting issues - since they are used in Single-Agent evaluations. In both datasets, the first fact serves as the patient's initial complaint. For \emph{Free Text} evaluation, the options are hidden from every agent and an LLM judge maps the final answer to one of the options or to \texttt{NONE}. Since our evaluation does not need training data, so every case is used for testing. For the planned post-training experiments, we will split the MedQA cases into $500$ training, $369$ validation, and $400$ test cases. The test split will consist of the first $400$ cases, which we will use for all comparisons.

% For the planned post-training experiments, we split the MedQA cases into $500$ training, $369$ validation and $400$ test cases. The test split is the first $400$ cases, which we use for all comparisons.

\begin{figure*}[t]
    \centering
    \includegraphics[width=0.8\linewidth]{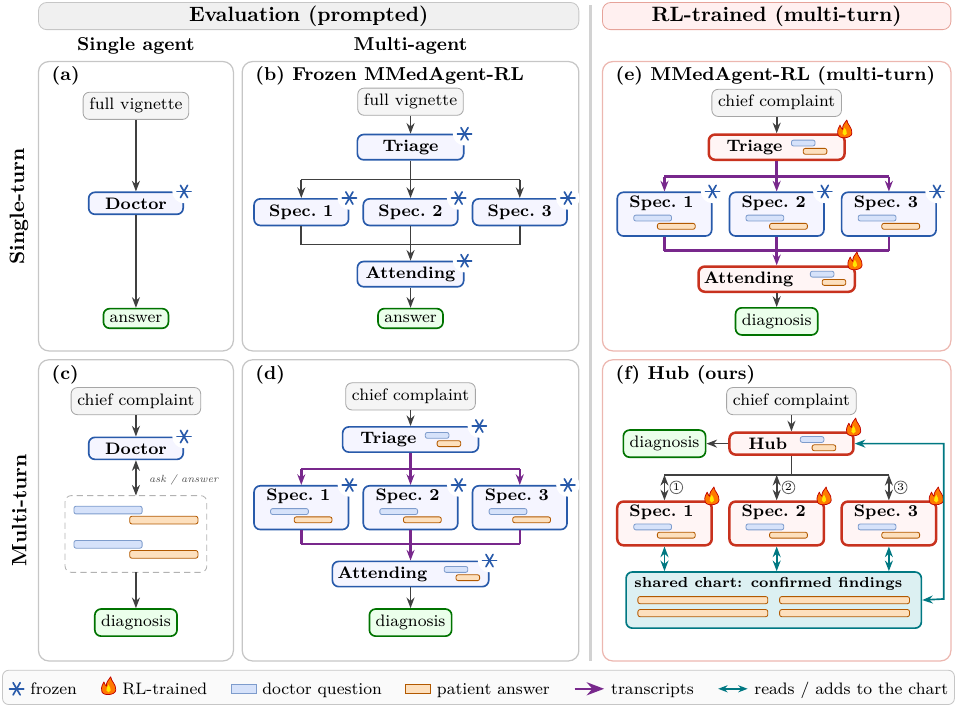}
    \caption{\textbf{Diagnostic tasks and agent architectures.} Top-row: Single turn where a) is a single generalist or b) is a specialist team (triage, three specialists, attending) which reads the full vignette. Bottom row: Multi-turn, where c) the single generalist (this is essentially reproducing the MediQ~\cite{li2024mediq} as a baseline) or d) the same specialist team starts from a chief complaint and interviews the patient under a shared question budget (40 questions). Subfigures e) and f) are for future work: e) MMedAgent-RL extended to multi-turn, whose triage and attending are trained with GRPO. f) Our proposed approach, the Hub, which merges the triage and attending into a single agent called the Hub. We evaluate a \textit{frozen} Hub for the purpose of this project.}
    \label{fig:eval}
\end{figure*}

\section{Method}
\label{sec:method}

Our work is \textbf{\textit{mainly}} an \underline{evaluation study}. We first evaluate single-agent and multi-agent doctors in a $2\times 2$ grid experiment design (Figure~\ref{fig:eval}, panels a--d). Once the deterioration has been studied, we propose the Hub architecture (panel f), a prompted multi-agent architecture designed to reduce this drop, and evaluate it on the same cases. We planned to use RLVR \& GRPO to help overcome the accuracy drop in multi-turn scenarios but ran out of time to implement it for this course project. We plan to continue working on our project even after the course ends and hope to incorporte the RL results in the near future.

% \todo{Previous stuff doesn't show this. We have 2 contributions and one of them is eval. So from that our work is 50\% eval, not mainly, HK: I wrote it that way since majority of our efforts had been concentrated towards the first contribution, we could change it if newer results are in}. 

% We first compare single-agent and multi-agent doctors in a $2\times 2$ design (Figure~\ref{fig:eval}, panels a--d) to measure how much accuracy drops when a doctor must interview the patient instead of reading the full case. We then propose the Hub (panel f), a prompted multi-agent architecture designed to reduce this drop, and evaluate it on the same cases. No model is trained in this work; we leave reinforcement learning to future work.

\subsection{Problem Formulation}
\label{sec:formulation}
% Every case is expressed as: $x = (s_0, F, q, \mathcal{O}, y^*)$. Which expands to - complaint $s_0$ (the first sentence from the vignette), a set of atomic facts $F = \{f_1, \dots, f_m\}$ representing information in the vignette ($S$), a clinical question $q$, the set of options $\mathcal{O}$ and the correct answer $y^* \in \mathcal{O}$. In the \emph{Single-Turn} setting, every doctor agent is given $S$ directly. In the \emph{Multi-Turn} setting, the agents see only $s_0$ and can ask the patient simulator ($\mathcal{P(S)}$) a maximum of $B = 40$ questions in total. For each question $u$, $\mathcal{P}$ returns the matching facts from $F$ verbatim i.e. selects the appropriate fact from $\mathcal{O}$, or replies \emph{``I'm sorry, I don't know the answer to that.''} if none match. Because both settings contain the \textit{same medical information}, any drop from \emph{Single-Turn} to \emph{Multi-Turn} measures how well the doctors ask questions.

Each case is a tuple $x = (s_0, F, q, \mathcal{O}, y^*)$: the initial presentation $s_0$ (the first sentence of the vignette, giving the patient's age, sex and chief complaint), a set of atomic facts $F = \{f_1, \dots, f_m\}$ that together carry the information in the full vignette $S$, the clinical question $q$, the answer options $\mathcal{O}$, and the correct answer $y^* \in \mathcal{O}$. In the \emph{Single-Turn} setting, every doctor agent reads the full vignette $S$ at once. In the \emph{Multi-Turn} setting, the agents start from $s_0$ alone and must learn the rest by questioning a simulated patient $\mathcal{P}$, with at most $B = 40$ questions per case across all agents. For each question $u$, $\mathcal{P}$ returns, word for word, the facts in $F$ that answer it, or replies \emph{``I'm sorry, I don't know the answer to that.''} if none do; it never adds information of its own. Since both settings draw on exactly the same facts, any drop in accuracy from \emph{Single-Turn} to \emph{Multi-Turn} reflects how well the doctors gather information by asking questions, not how much medicine they know.

\subsection{Architectures}
\label{sec:architectures}
Figure \ref{fig:eval} illustrates the different architectures we evaluate in this work. Each architecture is evaluated on two settings: MCQ and Free Text. 

\paragraph{MCQ and Free Text.}
In the \emph{MCQ} setting, we show the answer options, $\mathcal{O}$ to the agent, the specialists, and the attending which can potentially let agents use these options as a checklist and recognize the answer instead of producing it. In \emph{Free Text}, the options are hidden from every agent. A strict judge, using the same model, then maps each free-text diagnosis to one option or to \texttt{NONE}, which counts as wrong. The answer must name the same condition as the option; a broader, narrower or merely similar name does not count.

\paragraph{Single agent baselines.}
We implement two single-agent baselines (see Figure \ref{fig:eval} a and c) for each setting: Single-Turn and Multi-Turn. These employ the General Medicine doctor (single agent) of MediQ \citep{li2024mediq}. The General Medicine doctor is an LLM that is prompted via the system prompt (see Appendix \ref{app:prompts}) to behave like one.
% Our single-agent baseline is the General Medicine doctor of MediQ~\citep{li2024mediq}, which we chose because it is prompted to be a generalist doctor. Panel (a), represents the Single-turn MCQ setting whereas In panel (b), it starts from $s_0$ and asks up to $B = 40$ questions before giving a diagnosis i.e. Multi-Turn Free text setting.

\paragraph{Multi agent (prompted) baselines.} We implement two multi-agent baselines via prompting and no fine-tuning/training, for each of the two settings: Single-Turn and Multi-Turn. These two baselines have three major components: the \textit{triage LLM}, the \textit{specialists}, and the \textit{attending}. The triage LLM essentially acts as a router based on the input and selects three distinct specialists. The specialists diagnose independently, and the attending doctor combines their reasoning to produce a final diagnosis. The budget is split as $B = 5 + 3\times 10 + 5 = 40$ (5 - triage, 5 - attending, and 10 for each of the specialists).

\subsection{Proposed Methods for Closing the Gap}
\label{sec:proposed}

\paragraph{Hub architecture.}
In the fixed pipeline i.e. the multi-agent pipeline (Figure \ref{fig:eval} (d)), every case visits exactly three specialists, even when one would do. In the hub architecture (Figure \ref{fig:eval} (f) but all the models are frozen not trained), a single hub doctor interviews the patient ($\le 10$ questions) and decides at each turn whether to ask another question, consult a specialist ($1$ to $3$ consultations, $\le 10$ questions each) or answer (only after at least one consultation), so the total budget stays at $40$. All interviews are written into one shared chart that the hub reads. Each specialist returns only a short verdict (an answer and a one- or two-line reason) and never sees the other specialists' verdicts. An unusable hub reply is re-asked at most $2$ times, after which the case counts as \emph{hub failed}.

\paragraph{Multi-turn GRPO with verifiable rewards.}
We \textit{planned} to extend MMedAgent-RL to the \emph{Multi-Turn} setting. We planned to use a LoRA adapter that would be shared by the triage and attending doctors, is trained with GRPO~\citep{shao2024deepseekmathpushinglimitsmathematical}, while the specialists and the patient simulator stay frozen (see Figure \ref{fig:eval} e). Each case expands into a rollout tree. We sample $G_t = 8$ triage interviews; each valid one is passed to the three frozen specialists once, followed by $G_a = 8$ attending interviews. The reward is verifiable:

\begin{equation}
\begin{aligned}
    r &= \mathbb{1}[\hat{y} = y^*] - \lambda \cdot (n_{\text{triage}} + n_{\text{attending}})
      % &\quad - \beta \cdot \mathbb{1}[\text{no valid answer}],
\end{aligned}
\end{equation}

where $n$ counts the trained agents' questions (a turn with several question marks counts as several questions), and $\lambda = 0$ recovers a plain accuracy reward. 

% Attending advantages are normalized within each branch, and triage advantages across branches, using each branch's mean reward. \hl{This keeps the frozen specialists, which make about $80\%$ of all calls, out of the inner loop. Panel (e) shows the full version of this idea, in which every agent is trained jointly~\citep{liu2026llm};} we leave that to future work.

\subsection{Implementation Details}
\label{sec:impl}
Every turn passes the dialogue as plain text and requires a single JSON object as output. A sampling temperature of $\tau = 0$ on the first attempt, up to $2$ retries at $\tau = 0.7$. The system prompts are presented in Appendix \ref{app:prompts}. {All evaluations ran on one Modal H100 GPU serving \texttt{Qwen/Qwen3-30B-A3B-Instruct-2507-FP8} for MedQA and \texttt{Qwen3-VL-30B-A3B-Instruct-FP8} for NEJM, with vLLM and prefix caching. The same model plays the doctor, the patient and the judge.} Triage chooses from $20$ broad specialties (see Appendix \ref{app:specialties} for the full list), excluding Internal Medicine so that every specialist is unique. For GRPO, we planned to train \texttt{Qwen3-4B-Instruct-2507} $500$ training cases, use $369$ for validation, and a held out test set of $400$ paired cases for evaluation. Each step uses $8$ cases, and the trained agents sample at $\tau = 1.0$.

\begin{figure*}[h]
    \centering
    \includegraphics[width=\linewidth]{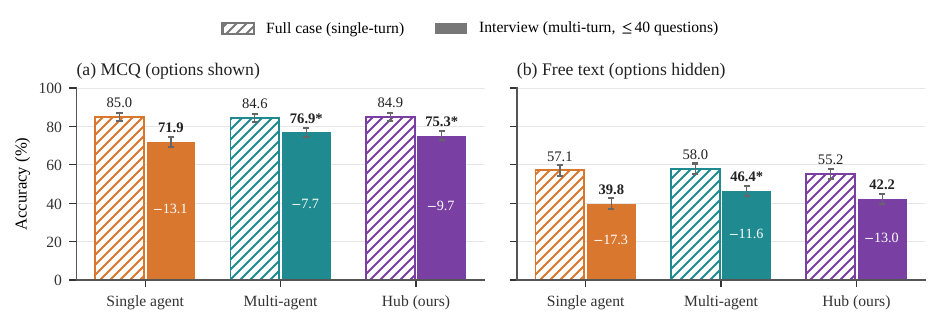}
    \caption{Diagnostic accuracy (\%) on all 1,269 MedQA cases. Full case: the doctor reads the whole vignette. Interview: it starts from the chief complaint and asks the simulated patient at most 40 questions. ${^*}$ Significantly more accurate than single agent in the interview setting: multi-agent (+5 points on MCQ, $p = 1.9 \times 10 ^ {-5}$; +6.6 points on free-text, $p = 10 ^ {-7}$) and the Hub in MCQ (+3.4 points, $p = 0.005$); error bars: 95\% Wilson intervals; white numbers: change from full case to
interview}
    \label{fig:accuracy}
\end{figure*}

\subsection{Experimental Design and Metrics}
\label{sec:design}
We run the full $2\times 2$ design (single- vs.\ multi-agent, \emph{Single-Turn} vs.\ \emph{Multi-Turn}) in both \emph{MCQ} and \emph{Free Text} on all $1{,}269$ MedQA cases, and repeat it on the $120$ NEJM cases. We also evaluate the Hub on both datasets. We use the following metrics:
\begin{itemize}[nosep, leftmargin=*]
    \item \textbf{Accuracy} with 95\% Wilson intervals, and the \textbf{drop} from \emph{Single-Turn} to \emph{Multi-Turn}. Every system sees the same cases, so we compare them with exact two-sided McNemar tests.
    \item \textbf{Fact recall}, the fraction of $F$ revealed during the interview, averaged over cases. It tests whether accuracy gains come from finding more of the patient's information.
    % \item \textbf{Failure analysis}, which sorts each wrong \emph{Multi-Turn} case into one of four groups: \hl{triage failed, the attending overruled a correct specialist, lost in the interview (correct in \emph{Single-Turn}), or wrong even with the full vignette.}
    % \item \textbf{Patient burden}, measured by how often the full budget is used, exact repeated questions, the rate of ``I don't know'' replies, and the share of turns that reveal a new fact. A good doctor should reach the diagnosis without wearing out the patient.
\end{itemize}

\section{Results}
\label{sec:results}

\subsection{Results on the MedQA dataset}
\label{sec:results-medqa}

\begin{figure}[h]
\centering
 \includegraphics[width=\columnwidth]{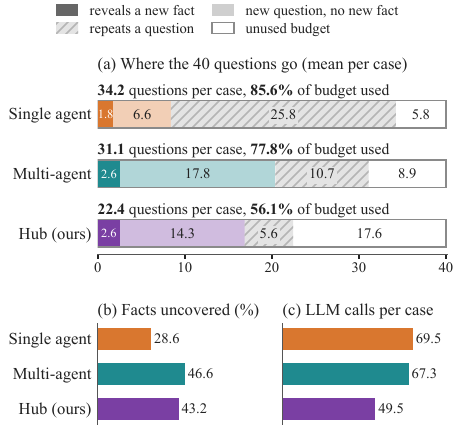}
\caption{How each system interviews (MCQ; free text shows the same pattern). (a) How the 40-question budget is spent. (b) Share of the case's atomic facts revealed during the interview. (c) LLM calls per case. 
% Table~\ref{fig:interview} lists the exact values.
}
\label{fig:interview}
\end{figure}

We compare the architectures on the same 1,269 MedQA cases across three independent axes: number of agents, number of turns, and whether $\mathcal{O}$ is provided. For multi-turn settings, we keep a constraint of at most 40 questions. Figure \ref{fig:accuracy} gives the accuracies , Figure \ref{fig:interview} describes how each system interviews the patient, Figure \ref{fig:fact_fig} relates accuracy to the number of facts uncovered. Table \ref{app:agreement} in Appendix \ref{app:medqa} analyses the agreement among specialists.

\paragraph{With the full case, adding specialists does not help.} When the doctor agent is presented with the full case (single-turn), the three systems are statistically indistinguishable in MCQ ($\approx 85\%$, $p > 0.5$ for every pair). On free-text, the single and multi-agent systems are close to each other, while the hub falls behind ($55.2\%$, $p = 0.014$ against the multi-agent). They also succeed and fail on mostly the same cases. Since every role in the system is played by the same model, a system can gain mainly by how the models are used. Therefore, the full case results serve as a reference point. They show what the system achieves when no information is missing. The performance of interview (multi-turn) setting are a \textit{measure of how well the system uses the models.}

\paragraph{Interviewing (multi-turn) costs every system. Multi-Agent loses the least.} Having to ask questions to uncover facts lowers the accuracy for all three systems ($p < 10^{-10}$ in every case). However, this drop is not equal. Multi-Agent drops 8 points in MCQ  and 12 points in free-text, the hub drops 10 and 13, while the single agent system drops 13 and 17 points on MCQ and free-text respectively. In this case, Multi-Agent is clearly ahead of single agent ($+5.0$ points in MCQ and $+6.6$ in free-text, both $p < 10^{-4}$). A specialist team doesn't know more, but under the same question budget, it is a better interviewer.

\paragraph{Multi-Agent does better by finding more facts, not be reasoning better.} From Figure \ref{fig:interview}, we can observe that the percentage of facts uncovered is the highest for the multi-agent system. This is 3 points higher than the Hub, and 18 points higher than the single agent system. Accuracy rises with the number of facts uncovered for every system. At the same number of facts uncovered, the multi-agent system and single agent system are similarly accurate (see Figure \ref{fig:fact_fig}). On cases where both single and multi agent uncovered the exact same facts, the gap disappears 74.3\% vs.\ 73.8\% in MCQ; 40.1\% vs.\ 43.1\% in free text, both not significant).

The difference lies in the cost of each question. The single agent uses almost all 40 questions, but over 75\% of them repeat an earlier question (number of distinct questions per case is only 8). In comparison, the multi-agent system asks 20 distinct questions. Splitting the budget among specialists appears to break repetitive loops that a single agent falls into, and much of the gain appears early. The triage LLM was able to uncover 35\% of the facts from the first 5 broad opening questions alone, which is more than what the single agent finds in 40 questions (29\% of the facts).

\begin{figure}[]
\centering
\includegraphics[width=\columnwidth]{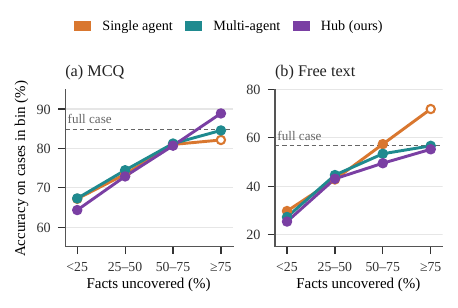}
\caption{Accuracy against the share of the case's facts uncovered in the interview. Hollow markers are bins with fewer than 100 cases; the dashed line is the mean full-case accuracy. Each point is the accuracy on only the cases in that bin.}
\label{fig:fact_fig}
\end{figure}

\paragraph{Agreement among specialists signals correctness, but many of their errors are shared.} Table \ref{app:agreement} breaks down the multi-agent cases by how many specialists chose the same option. We find that agreement is a strong signal of correctness. When all three specialists agree, the answer is right 83--91\% of the time. When only two specialists agree, the pair is right about half the time in MCQ, and 69--71\% of the time in free-text. When none agree, the accuracy is much lower (10--26\%). 

In it also observed that interviewing makes the specialists disagree more often. Unanimity drops from 87\% to 80\% of MCQ cases and from 54\% to 40\% in free text.

The attending is useful in case where specialists disagree, and when the options are shown (MCQ). On MCQ interviews where only two specialists agree, it departs from the pair 63 times and is right in 40 of them, improving on these cases from 47\% (majority vote) to 58\%. However, in the \textit{free-text case}, the same effect is not observed. When the attending departs from the pair, it is right in only 11 of 46 cases, and in 28 of them, the answer doesn't match any option. In the \textit{full case} setting, there is no difference in MCQ, but it does worse in free-text (60.6\% vs. 71.2\%). 

\paragraph{The Hub nearly matches Multi-Agent, while asking fewer questions.} On the MCQ interview setting, the Hub reaches 75.3\%, and multi-agent reaches 76.9\% with no significant difference ($p = 0.15$). The Hub is clearly ahead of the single agent ($+3.3$ points, $p = 0.005$). It reaches this performance with fewer questions. From Figure \ref{fig:interview}, it uses 56\% of its question budget, needs about 25\% fewer LLM calls (49.5 vs. 67.3), and the questions asked are more productive (11.4\% reveal a new fact, against 8.3\%). In free-text, there is still a gap. The Hub reaches 42.2\%, which is marginally ahead of the single agent ($p = 0.05$), and falls behind the multi-agent setup ($p < 0.001$).

Analyzing the traces reveals how the Hub spends its budget. It initially interviews the patient (maximum of 5 questions), after which it is forced to consult one, two, or three specialists. After that it rarely asks the patient anything. It consults more on cases that are harder (the accuracy is 81\% when one consultation is sufficient and 59\% when it needs all three). The Hub's accuracy is comparable to both of the other systems on cases where they uncovered the exact same facts ($p > 0.08$ on every comparison).

\begin{figure*}[h]
    \centering
    \includegraphics[width=\linewidth]{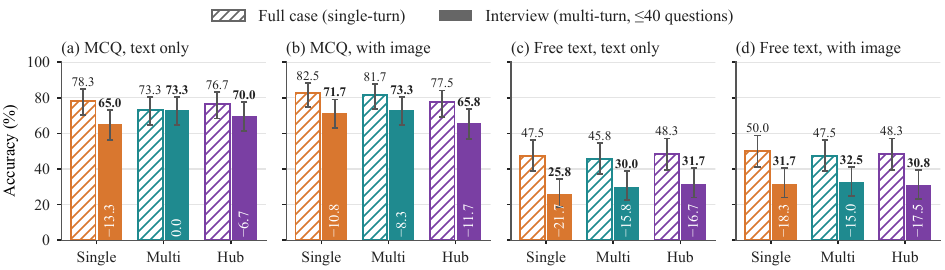}
    \caption{Diagnostic accuracy (\%) on the 120 NEJM cases. White numbers give the change from full case to interview. Error bars: 95\% Wilson intervals
    % The only significant difference between two systems is in the text-only MCQ interview, where multi-agent is more accurate than single agent ($+8.3$ points, $p = 0.031$). Exact McNemar tests are used to check significance.
    }
    % without correcting for multiple comparisons.}
    \label{fig:nejm_accuracy}
\end{figure*}

\subsection{Results on the NEJM dataset}
\label{sec:results_nejm}

\begin{figure}[h]
    \centering
    \includegraphics[width=0.9\columnwidth]{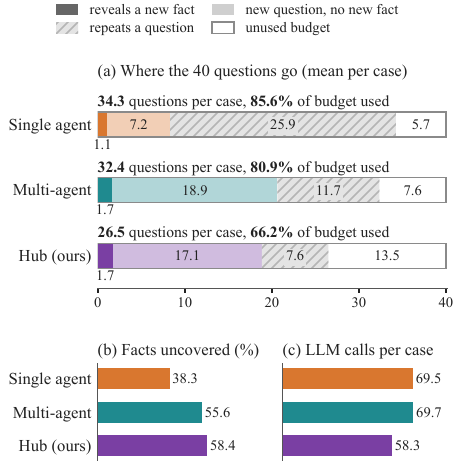}
    \caption{How each system interviews on NEJM (MCQ, text only; the other conditions show a similar pattern). The number under each bar is the count of questions that reveal a new fact.}
    \label{fig:nejm_interview}
\end{figure}

\begin{figure}[h]
    \centering
    \includegraphics[width=\columnwidth]{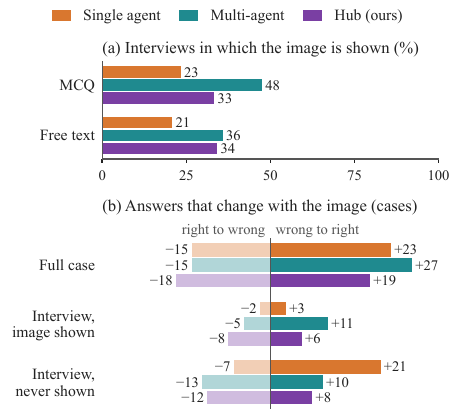}
    \caption{The clinical image on NEJM. (a) Share of the 120 interviews in which it is shown. (b) Cases whose answer changes between the text-only and the image run (MCQ and free-text together).}
    \label{fig:nejm_image}
\end{figure}

In an effort to make the setup as realistic as possible, we also benchmark the performance of the three architectures on 120 NEJM cases. These cases have five options, fewer facts (3.4 per case on average, against 11.2 in MedQA), and a \textbf{clinical image}, such as a photograph of a rash or a CT scan. So, in addition to the three independent axis described in Section~\ref{sec:results-medqa}, we add another axis that controls whether the image was shown to the agent or not. In the runs with images, every doctor sees the image when given the full case. In an image-enabled interview, the patient shows it to the doctor \textit{only} when asked about the examination, imaging or tests. All roles are played by \texttt{Qwen3-VL-30B-A3B-Instruct-FP8}. Figure \ref{fig:nejm_accuracy} gives the accuracies, Figure \ref{fig:nejm_image} describes how the image is used and Figure \ref{fig:nejm_interview} breakdowns multi-turn conversations using broad summary statistics.  

% Appendix \ref{app:nejm} gives more details.

\paragraph{With the full case, the three systems are again similar.} This result matches what we observed in Section ~\ref{sec:results-medqa}. Figure \ref{fig:nejm_accuracy} shows that the three systems are  statistically indistinguishable ($p > 0.14$ for every pair) and they reach 73--83\% in MCQ and 46--50\% in free-text in terms of accuracy. Hence, when no information is missing, adding specialists does not help.

% When the doctor agent is presented with the full case, the three systems are , see Figure ). They reach  This matches MedQA: when no 

\paragraph{Interviewing costs accuracy, mostly in free-text.} The interview setting lowers the accuracy of all 3 systems by 15--22 points in free-text ($p \leq 0.003$). In MCQ, the single agent drops 13 points with text only and 11 points with the image, while Multi-Agent drops \textbf{0} (which is quite surprising) and 8 points (not significant). Multi-Agent is ahead of the single agent in all four interview settings, but the gap is only significant in text-only MCQ
% ($+8.3$ points, $p = 0.031$)
. As on MedQA, it also uncovers more facts as compared to Single-Agent (56\% vs.\ 38\% in text-only MCQ; see Figure \ref{fig:nejm_interview}). 
% With only 120 cases, these results support our MedQA findings, but do not prove them on their own.

\paragraph{The image rarely comes up, and seeing it changes little.} Every doctor is told that an image exists and that it can ask to see it. Despite this, the image is shown in only 234 of the 720 interviews (Figure \ref{fig:nejm_image}a). To see if it helps, Figure \ref{fig:nejm_image}b compares each answer with the answer of the same system on the same case with text only. When the image is shown, 20 answers go from wrong to right and 15 go from right to wrong (15\% of the answers change). However, when it is never shown, the answers change just as often (15\%, 39 become right and 32 become wrong). Therefore, most of these changes likely come from the variation between two interviews, and not from the image.

\paragraph{The Hub again asks fewer questions than Multi-Agent.} The Hub asks 20--27 questions per case, while Multi-Agent asks 26--32. Both uncover a similar share of the facts (52--58\% vs.\ 53--56\%). There is no significant difference in accuracy between the Hub and the other two systems in any setting.

\section{Discussion}
\label{sec:discussion}

\paragraph{Multiple-choice options hide tunnel vision.}
Visible answer choices hand a single generalist a short checklist of answer options. Without them, a single doctor easily fixates on its first impression from observing the chief complaint. Over 75\% of its questions repeat an earlier question. On the other hand, a specialist team spreads its inquiry across specialists, under the same question budget. This uncovers 18 points more of the patient's facts (on MedQA), marking significant gains on MCQ. 

\paragraph{Adaptive consultation saves questions, not free-text accuracy.} The Hub stops early and consults only the specialists it needs. This is reflected in its low budget use, and improve question productivity. This is sufficient to match the multi-agent setup on MCQ, but not free-text. On, NEJM, its final answer is always one of the consulted specialist's answers, which implies that the Hub chooses between specialists rather than correcting them. Thus, it gains little when none of the specialists are correct.

\paragraph{Prompting's efficiency ceiling motivates team RL.}
Prompted doctors still waste a considerable amount of their budget. Single agent repeats over 75\% of its questions on MeqQA, and on NEJM the doctors never request the clinical image in 67.5\% (486 of 720) of the interviews. Teaching doctors to maximize information gain per turn, request decisive tests early, and stop once confident is exactly where multi-turn GRPO is needed next.

\section{Conclusion and Future Work}
\label{sec:conclusion}

Static medical exams test clinical recall when every clue is visible, not conversational history taking. Across $1{,}269$ MedQA and $120$ NEJM cases under a matched 40-question budget, multi-specialty teams consistently cushion the severe drop from vignettes to live free-text interviews by uncovering more hidden evidence. Our proposed architecture, the Hub, gathers information more efficiently. It matches the multi-agent setup in MCQ interview settings while asking 28\% fewer questions, though it still falls behind it on the free-text setting.

Next, we will execute our multi-turn GRPO-RLVR training pipeline with explicit turn penalties on our 500/369/400 split, and extend evaluation to diverse doctor models, external patient simulators, and noisy human-like patients on CRAFT-MD and DDXPlus.

\section{Limitations}
\label{sec:limitations}

% \begin{itemize}[nosep, leftmargin=*]
%     \item \textbf{Single model family:} MedQA used \texttt{Qwen3-30B-A3B} (NEJM used \texttt{Qwen3-VL-30B}) for doctors, patient, and judge; stronger or specialized models may behave differently.
%     \item \textbf{Idealized patient simulator:} Verbatim fact lookup omits human vagueness, forgetfulness, and misinformation.
%     \item \textbf{Benchmark boundaries:} Some MedQA items assume visible options, while NEJM's 120 cases limit statistical power.
%     \item \textbf{Prompted evaluation:} Completed runs evaluate prompted architectures; full GRPO post-training remains in progress.
% \end{itemize}

\begin{itemize}[nosep, leftmargin=*]
    \item \textbf{Tested with a single model \& model family:} All Modal runs used \texttt{Qwen/Qwen3-30B-A3B-Instruct-2507-FP8} (for MedQA) and \texttt{Qwen3-VL-30B-A3B-Instruct-FP8} (for NEJM) as doctor, patient, and free-text judge. Performing these experiments with different (larger) models would yield interesting results that may not match with our findings.
    \item \textbf{No multiple run analysis across seeds:} We ran all experiments on a single seed. Future work would include running across multiple seeds and examine the variance across them for more reliable conclusions.
    \item \textbf{Our patient simulator is unrealistic:} Our patient models state medical information perfectly with perfect accuracy and without errors in language. This is unrealistic, since people are forgetful, communicate imprecisely and may simply state falsehoods. A doctor LLM must be tested against these as a show of resilience in the real world. 
\end{itemize}

\section{Ethical Considerations}
\label{sec:ethics}

Public benchmarks like MedQA and NEJM Image Challenge are widely circulated online, so model scores may partially reflect pretraining exposure rather than pure generalization; post-cutoff clinical data is essential for future validation. More critically, even our strongest interactive system solves under half of free-text cases, so conversational agents must never replace licensed clinicians and carry serious automation-bias risks. Finally, evaluating only crisp, standard-English patient simulations risks masking demographic and linguistic disparities---a harm of allocation requiring multilingual testing, fairness auditing, and clinical oversight before any real-world deployment.

\bibliography{custom}

\appendix
\onecolumn

\section{Hub Architecture Diagram}
\label{app:algorithms}

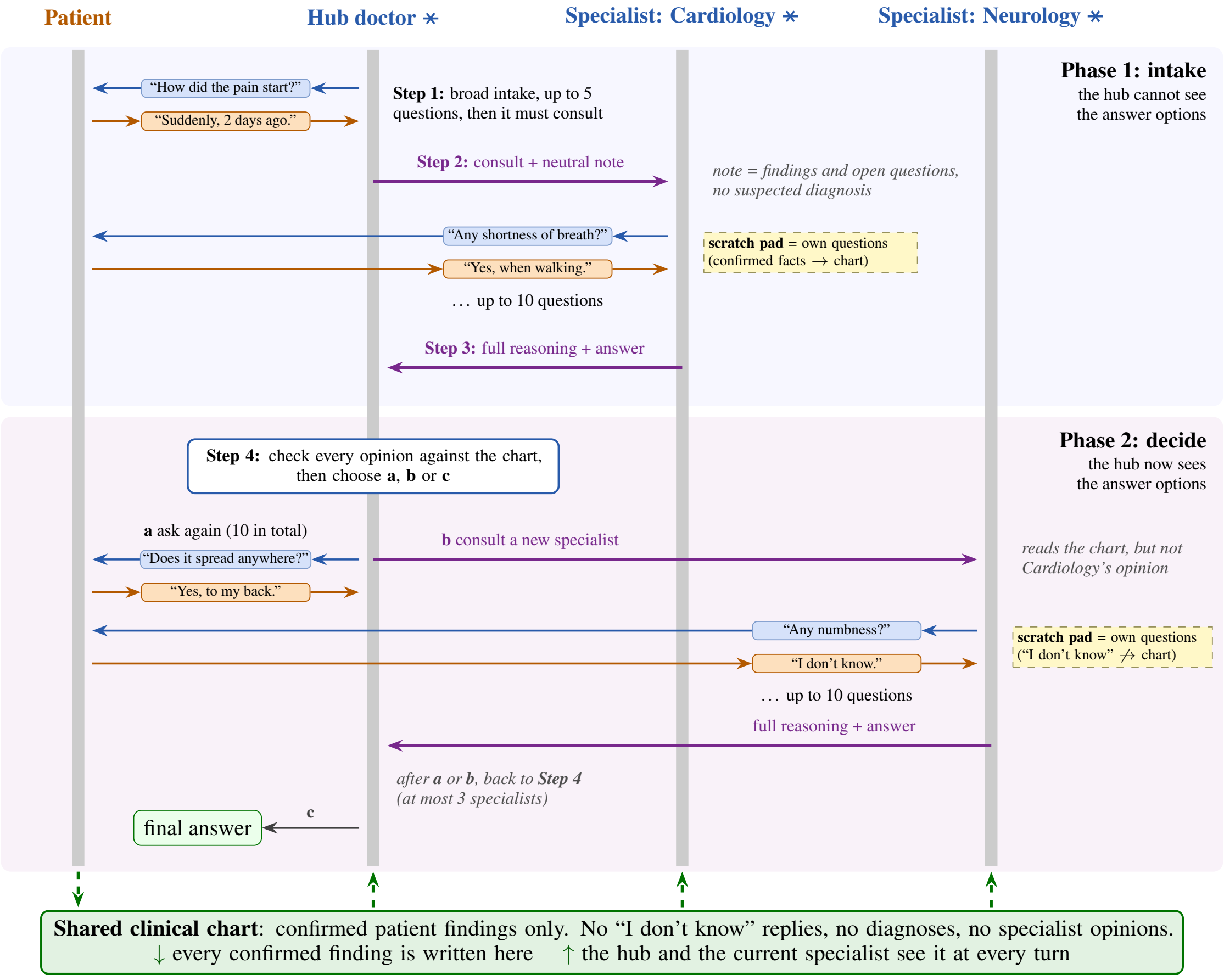
\begin{figure}[htbp]
\centering
\resizebox{0.92\textwidth}{!}{%
\begin{tikzpicture}[x=1cm,y=-0.78cm]
% phases
\fill[blue!3,rounded corners=4pt] (-1.1,0.55) rectangle (16.3,7.1);
\fill[violet!5,rounded corners=4pt] (-1.1,7.3) rectangle (16.3,15.6);
\node[stagehead,anchor=north east,align=right] at (16.2,0.65) {Phase 1: intake\\[-1pt] {\scriptsize\mdseries the hub cannot see}\\[-2pt] {\scriptsize\mdseries the answer options}};
\node[stagehead,anchor=north east,align=right] at (16.2,7.4) {Phase 2: decide\\[-1pt] {\scriptsize\mdseries the hub now sees}\\[-2pt] {\scriptsize\mdseries the answer options}};
% lifelines
\foreach \x/\t/\c in {0/Patient/orange!70!black,4.2/Hub doctor \snow/frozen,8.6/Specialist: Cardiology \snow/frozen,13/Specialist: Neurology \snow/frozen}{
  \node[font=\small\bfseries,text=\c] at (\x,0) {\t};
}
\foreach \x in {0,4.2,8.6,13}{\draw[gray!40,line width=5pt] (\x,0.6) -- (\x,15.5);}
% 1: intake
\node[qbub,minimum width=24mm] (h1) at (2.1,1.3) {``How did the pain start?''};
\node[abub,minimum width=24mm] (p1) at (2.1,1.9) {``Suddenly, 2 days ago.''};
\draw[->,frozen,thick] (4.0,1.3) -- (h1.east); \draw[->,frozen,thick] (h1.west) -- (0.2,1.3);
\draw[->,orange!70!black,thick] (0.2,1.9) -- (p1.west); \draw[->,orange!70!black,thick] (p1.east) -- (4.0,1.9);
\node[font=\scriptsize,anchor=west,align=left] at (4.35,1.6) {\textbf{Step 1:} broad intake, up to 5\\ questions, then it must consult};
% 2: first consult
\draw[hflow] (4.2,3.0) -- node[above,font=\scriptsize,text=handoff] {\textbf{Step 2:} consult + neutral note} (8.4,3.0);
\node[note,anchor=west,align=left] at (8.9,3.0) {note = findings and open questions,\\ no suspected diagnosis};
\node[qbub,minimum width=24mm] (c1) at (6.4,4.0) {``Any shortness of breath?''};
\node[abub,minimum width=24mm] (c2) at (6.4,4.6) {``Yes, when walking.''};
\draw[->,frozen,thick] (8.4,4.0) -- (c1.east);
\draw[->,frozen,thick] (c1.west) -- (0.2,4.0);
\draw[->,orange!70!black,thick] (0.2,4.6) -- (c2.west);
\draw[->,orange!70!black,thick] (c2.east) -- (8.4,4.6);
\node[font=\scriptsize] at (6.4,5.2) {\dots\ up to 10 questions};
\node[pad,anchor=west,text width=29mm] at (8.9,4.3) {\textbf{scratch pad} = own questions\\ (confirmed facts $\to$ chart)};
% 3: opinion
\draw[hflow] (8.6,6.4) -- node[above,font=\scriptsize,text=handoff] {\textbf{Step 3:} full reasoning + answer} (4.4,6.4);
% 4: decision
\node[box,draw=frozen,fill=white,thick,font=\scriptsize,text width=50mm] (dec) at (4.2,8.2) {\textbf{Step 4:} check every opinion against the chart,\\ then choose \textbf{a}, \textbf{b} or \textbf{c}};
% 4a: ask the patient again
\node[qbub,minimum width=24mm] (h2) at (2.1,9.9) {``Does it spread anywhere?''};
\node[abub,minimum width=24mm] (p2) at (2.1,10.5) {``Yes, to my back.''};
\draw[->,frozen,thick] (4.0,9.9) -- (h2.east); \draw[->,frozen,thick] (h2.west) -- (0.2,9.9);
\draw[->,orange!70!black,thick] (0.2,10.5) -- (p2.west); \draw[->,orange!70!black,thick] (p2.east) -- (4.0,10.5);
\node[font=\scriptsize] at (2.1,9.4) {\textbf{a} ask again (10 in total)};
% 4b: consult another specialist
\draw[hflow] (4.2,9.9) -- node[above,font=\scriptsize,text=handoff,pos=0.26] {\textbf{b} consult a new specialist} (12.8,9.9);
\node[qbub,minimum width=24mm] (n1) at (10.8,11.2) {``Any numbness?''};
\node[abub,minimum width=24mm] (n2) at (10.8,11.8) {``I don't know.''};
\draw[->,frozen,thick] (12.8,11.2) -- (n1.east); \draw[->,frozen,thick] (n1.west) -- (0.2,11.2);
\draw[->,orange!70!black,thick] (0.2,11.8) -- (n2.west); \draw[->,orange!70!black,thick] (n2.east) -- (12.8,11.8);
\node[font=\scriptsize] at (10.8,12.4) {\dots\ up to 10 questions};
\node[pad,anchor=west,text width=27mm] at (13.3,11.5) {\textbf{scratch pad} = own questions\\ (``I don't know'' $\not\to$ chart)};
\node[note,anchor=west,align=left] at (13.3,9.9) {reads the chart, but not\\ Cardiology's opinion};
\draw[hflow] (13,13.3) -- node[above,font=\scriptsize,text=handoff,pos=0.26] {full reasoning + answer} (4.4,13.3);
\node[note,anchor=west,align=left] at (4.4,14.1) {after \textbf{a} or \textbf{b}, back to \textbf{Step 4}\\ (at most 3 specialists)};
% 4c: answer
\node[box,fill=green!8,draw=green!45!black,font=\small] (fa) at (1.7,14.8) {final answer};
\draw[flow] (4.0,14.8) -- node[above,font=\scriptsize] {\textbf{c}} (fa);
% chart
\node[chart,text width=160mm,anchor=north] at (7.6,16.3) {\textbf{Shared clinical chart}: confirmed patient findings only. No ``I don't know'' replies, no diagnoses, no specialist opinions.\\
{\footnotesize \textcolor{green!35!black}{$\downarrow$} every confirmed finding is written here \quad \textcolor{green!35!black}{$\uparrow$} the hub and the current specialist see it at every turn}};
\draw[->,green!45!black,very thick,dashed] (0,15.6) -- (0,16.25);
\foreach \x in {4.2,8.6,13}{\draw[->,green!45!black,very thick,dashed] (\x,16.25) -- (\x,15.6);}
\end{tikzpicture}%
}
\caption{\textbf{Our Hub at test time, read top to bottom.} One hub doctor asks up to 5 intake questions and must then consult a specialist. From then on it sees the answer options (MCQ only) and can ask the patient again, consult another specialist, or answer. It consults 1--3 different specialists, one at a time, and reads each one's full reasoning and answer. The budget is $10 + 3\times 10 = 40$ questions. All agents are frozen (prompted, not trained).}
\label{fig:alg-s2-test}
\end{figure}

\begin{table}[htbp]
\centering
\small
\begin{tabularx}{0.95\textwidth}{lXX}
\toprule
& \textbf{Multi-Agent (Fixed Team)} & \textbf{Adaptive Hub (Ours)} \\
\midrule
Who routes & Triage doctor, once, picking 3 departments & Hub doctor, one specialist at a time, stopping early \\
Specialists per case & Always 3 (distinct departments) & 1 to 3, chosen adaptively by the hub \\
Final decision & Attending physician & Hub doctor \\
Specialists see & Triage referral transcript & Confirmed-findings shared chart (no prior verdicts) \\
Coordinator sees & Full interviews and opinions of all 3 specialists & Shared chart plus each specialist's short verdict \\
Trained roles (RL) (Future Work) & Triage \flame, Attending \flame & Hub \flame, Specialists \flame \\
Maximum questions & $5 + 3\times 10 + 5 = 40$ & $10 + 3\times 10 = 40$ \\
\bottomrule
\end{tabularx}
\caption{{Side-by-side comparison of our two multi-agent architectures}}
\label{tab:alg-compare}
\end{table}

\twocolumn

\onecolumn

\section{20 Broad Specialties}
\label{app:specialties}

% \paragraph{The 20 broad specialties.}
\begin{table}[H]
\centering
\small
\setlength{\tabcolsep}{4pt}
\begin{tabularx}{\columnwidth}{@{}>{\raggedright\arraybackslash}p{0.43\columnwidth}>{\raggedright\arraybackslash}X@{}}
\toprule
\textbf{Specialty} & \textbf{Scope} \\
\midrule
Cardiology & heart, blood vessels \\
Pulmonology & lungs, breathing \\
Gastroenterology & digestive tract, liver, pancreas \\
Nephrology & kidneys, fluids, electrolytes \\
Urology & urinary tract, male reproductive \\
Endocrinology & hormones, diabetes, metabolism \\
Hematology and Oncology & blood disorders, cancers \\
Rheumatology and Immunology & autoimmune, joints, allergy, immune deficiency \\
Infectious Disease & infections \\
Neurology & brain, spinal cord, nerves, muscles \\
Psychiatry & mental, behavioral \\
Dermatology & skin, hair, nails \\
Ophthalmology & eyes \\
Otolaryngology & ear, nose, throat \\
Orthopedics & bones, joints, musculoskeletal \\
Obstetrics and Gynecology & pregnancy, female reproductive \\
Pediatrics & children, newborns, development \\
Medical Genetics & inherited, inborn metabolic \\
General Surgery & abdominal, hernias, trauma \\
Emergency and Critical Care Medicine & acute life-threatening illness, poisoning, anesthesia \\
\bottomrule
\end{tabularx}
\caption{\textbf{The 20 broad specialties} that triage chooses from.}
\label{tab:specialties}
\end{table}

% \paragraph{Compute and pilot note.}
% All main runs used one Modal H100 running vLLM FP8 with prefix caching. Representative qualitative traces appear in 
% \todo{add this table; Table \ref{tab:cases} is a placeholder from earlier.}.
% Table~\ref{tab:cases}.

\section{System Prompts}
\label{app:prompts}

This section of the appendix presents the system prompts used for the agents in each of the architectures evaluated on. 

\newtcolorbox{promptbox}[2][]{breakable,enhanced,colback=black!3,colframe=black!45,boxrule=0.5pt,arc=1.5pt,left=5pt,right=5pt,top=3pt,bottom=3pt,fonttitle=\small\bfseries,coltitle=black,colbacktitle=black!10,title={#2},fontupper=\small,#1}

\begin{promptbox}{Single agent and specialists}
You are an experienced \textit{$\langle$specialty$\rangle$} doctor. Think about the case from the perspective of your specialty, and answer the clinical question as accurately as you can.
\end{promptbox}

\begin{promptbox}{Triage doctor (multi-agent)}
You are a triage doctor in a hospital. Your job is to gather the initial clinical picture and send each patient to the specialists whose expertise is most relevant to the patient's problem.
\end{promptbox}

\begin{promptbox}{Attending physician (multi-agent)}
You are the attending physician who makes the final decision on a case after consulting several specialists. Specialists can be wrong and can disagree with each other. Weigh their reasoning against the patient's clinical findings and your own clinical judgment instead of simply following the majority.
\end{promptbox}

\begin{promptbox}{Hub doctor (hub)}
You are the attending physician in charge of a patient. You gather the clinical picture, consult specialists one at a time, and make the final decision. Specialists can be wrong and can disagree with each other. Weigh their reasoning against the patient's clinical findings and your own clinical judgment instead of simply adopting a specialist's answer.
\end{promptbox}

\begin{promptbox}{Simulated patient}
You simulate a patient talking to a doctor. You may only use a fixed, numbered list of facts about the patient. You never add information that is not in the list.
\end{promptbox}

\begin{promptbox}{Free-text judge}
You are a strict medical examiner. You decide which of a question's answer options a doctor's free-text answer names, if any. Medicine is a precise science: a related, broader or neighbouring answer is not the same answer.
\end{promptbox}

\begin{promptbox}{Free-text answer rule (added in free-text runs)}
There are no answer options: write the answer yourself as free text. Give exactly ONE answer, stated with full clinical precision: name the exact disease (with its type, subtype, cause or organism where relevant), the exact drug, the exact test or procedure, or the exact mechanism the question asks for. Vague or overly general answers, hedged answers and answers that name more than one possibility are graded as wrong. Put only the answer itself (a short phrase) in the ``answer'' field and your reasoning in the ``reasoning'' field.
\end{promptbox}

\begin{promptbox}{Output-format rule (ends every system prompt)}
Output format rule, which you must follow strictly: your entire reply must be exactly ONE JSON object and nothing else. Do not write any text, note, explanation, heading or markdown before or after it. Do not write more than one JSON object, and do not change your mind after writing it: decide first, then write the single JSON object.
\end{promptbox}

\subsection*{NEJM cases}
On the NEJM cases, every role uses exactly the same system prompt as on MedQA.
 When the clinical image is used, the image is attached to the doctor's message: from the start with the full case, and in the interview only once the patient has revealed it. In the interview, three lines are also added to the per-turn messages. Here \textit{$\langle$type$\rangle$} is the kind of image (for example X-ray, CT scan or dermatology) and \textit{$\langle$k$\rangle$} is the number of the image fact.

\begin{promptbox}{Added to the initial presentation shown to every doctor}
(A \textit{$\langle$type$\rangle$} image of the findings is available; ask to see it if you want to look at it.)
\end{promptbox}

\begin{promptbox}{Added to the patient's numbered fact list}
\textit{$\langle$k$\rangle$}. Picture of the findings (\textit{$\langle$type$\rangle$} image), shown to the doctor when they ask to see it or ask about the examination, imaging or test results.
\end{promptbox}

\begin{promptbox}{Added to the patient's instructions}
Fact \textit{$\langle$k$\rangle$} is a picture of the findings. Select fact \textit{$\langle$k$\rangle$} as well (together with any other matching facts) whenever the doctor asks to see something, or asks about the physical examination, imaging, scans, X-rays, photographs, biopsy, test results, or what something looks like.
\end{promptbox}

\section{Additional MedQA Results}
\label{app:medqa}

\begin{table*}[h]
\centering
\small
\setlength{\tabcolsep}{5pt}
\renewcommand{\arraystretch}{1.15}
\begin{tabular}{l c>{\columncolor{multiagent!7}}c c>{\columncolor{multiagent!7}}c}
\toprule
 & \multicolumn{2}{c}{\textbf{MCQ}} & \multicolumn{2}{c}{\textbf{Free text}} \\
\cmidrule(lr){2-3}\cmidrule(lr){4-5}
 & Full case & \multicolumn{1}{c}{Interview} & Full case & \multicolumn{1}{c}{Interview} \\
\specialrule{\lightrulewidth}{\aboverulesep}{0pt}
\rowcolor{multiagent!20}
\multicolumn{5}{l}{\textcolor{multiagent!75!black}{\textbf{How often do the three specialists agree?} (\% of cases)}} \\
\quad\allagree All three give the same answer & 86.6 & 79.6 & 53.7 & 39.9 \\
\quad\twoagree Two give the same answer, the third differs & 12.9 & 18.9 & 12.8 & 15.3 \\
\quad\noneagree No two give the same answer & 0.5  & 1.5  & 33.5 & 44.9 \\
\rowcolor{multiagent!20}
\multicolumn{5}{l}{\textcolor{multiagent!75!black}{\textbf{How often is the answer right?} (\%)}} \\
\quad\allagree When all three agree & 91.1 & 83.0 & 88.7 & 82.9 \\
\quad\twoagree When two agree, taking the answer of those two (majority vote) & 51.6 & 47.1 & 71.2 & 68.8 \\
\quad\twoagree When two agree, taking the attending's final answer & 52.2 & 58.4 & 60.6 & 60.9 \\
\rowcolor{multiagent!20}
\multicolumn{5}{l}{\textcolor{multiagent!75!black}{\textbf{Could a better way of combining the specialists help?} (\%)}} \\
\quad Final answer is right (all cases)            & 86.0 & 77.5 & 58.9 & 46.8 \\
\quad At least one specialist is right (all cases) & 90.6 & 83.1 & 65.8 & 55.2 \\
\quad Wrong final answers that all three specialists gave (\% of wrong answers) & 54.9 & 60.2 & 14.8 & 12.1 \\
\specialrule{\heavyrulewidth}{0pt}{\belowrulesep}
\end{tabular}
\caption{Agreement among the three specialists of the multi-agent system (cases where triage succeeded). In free-text, two answers agree if the judge maps them to the same option. Each symbol is one specialist, and matching symbols mean matching answers. Shaded columns are the interview setting.}
\label{app:agreement}
\end{table*}

\end{document}